\documentclass[letterpaper]{article} % DO NOT CHANGE THIS
\usepackage{aaai2027}  % DO NOT CHANGE THIS
\usepackage[hyphens]{url}  % DO NOT CHANGE THIS
\usepackage{graphicx} % DO NOT CHANGE THIS
\usepackage{natbib}  % DO NOT CHANGE THIS AND DO NOT ADD ANY OPTIONS TO IT
\usepackage{caption} % DO NOT CHANGE THIS AND DO NOT ADD ANY OPTIONS TO IT
\usepackage{algorithm}
\usepackage{algorithmic}

\usepackage{newfloat}
\usepackage{listings}

\usepackage{booktabs}
\usepackage{tabularx}
\usepackage{multirow}
\usepackage{makecell}
\usepackage{adjustbox}
\usepackage{float}
\usepackage{colortbl}
\usepackage{amsmath}
\usepackage{amssymb}

\usepackage[table]{xcolor}
\usepackage[most]{tcolorbox}
\usepackage{xcolor}

\DeclareCaptionStyle{ruled}{labelfont=normalfont,labelsep=colon,strut=off} % DO NOT CHANGE THIS
\floatstyle{ruled}
\newfloat{listing}{tb}{lst}{}
\floatname{listing}{Listing}

\usepackage{booktabs}

\title{Super-Mem: A Structure-Preserving Agent Memory Framework for Long-Term Large Language Model Agents}
\author{
	Jinying Xiao\textsuperscript{\rm 1},
	Bin Ji\textsuperscript{\rm 1}\corresponding,
	Xiaopeng Li\textsuperscript{\rm 1},
	Jianling Li\textsuperscript{\rm 1},\\
	Xiaodong Liu\textsuperscript{\rm 1}\corresponding,
	Jun Ma\textsuperscript{\rm 1},
	Chao Wang\textsuperscript{\rm 2}
}

\affiliations{
	\textsuperscript{\rm 1}National University of Defense Technology\\
	\textsuperscript{\rm 2}Qinghai Normal University\\
	\{jinyingxiao, jibin, xiaopengli,
	jianlingl, liuxiaodong, majun\}@nudt.edu.cn,\\
	202433341016@stu.qhnu.edu.cn
}

\begin{document}

\maketitle

\begin{abstract}
Long-term LLM agents should recover and combine evidence distributed across extended interaction histories. Existing memory systems reduce storage and retrieval costs by grouping and compressing interaction histories. However, these operations can weaken cross topic associations and fail to preserve temporal or entity connections, leaving multi-step queries with incomplete evidence chains.
We propose Super-Mem, a structure-preserving framework for memory parsing, organization, and retrieval. Super-Mem first fuses overlapping text regions into coherent memory units. Then, it applies uncertainty-aware overlapping assignment to retain ambiguous memories in a limited number of related clusters, followed by constrained cluster integration that preserves essential contextual and evidential information. To quantify structural changes introduced by compression, we develop the Structural Fidelity Score, which compares cluster transition patterns before and after integration. During retrieval, Super-Mem adaptively retrieves complementary memories when the initial context is insufficient.
Experiments on LoCoMo and LongMemEval-S demonstrate consistent improvements across multiple models. On LoCoMo, Super-Mem achieves the best overall BLEU under all evaluated models, outperforming the strongest baseline by up to 6.95 points. On LongMemEval-S, it achieves the highest accuracy under evaluated models, outperforming the strongest baseline by up to 7.60 percentage points. Ablation and perturbation analyses further identify relational organization as the primary contributor to these gains and reveal a consistent decline in answer quality as structural drift increases. These results demonstrate the effectiveness of structure preservation in building compact and reliable long-term agent memory.
\end{abstract}

\begin{figure*}
	\centering
	\includegraphics[width=\textwidth]{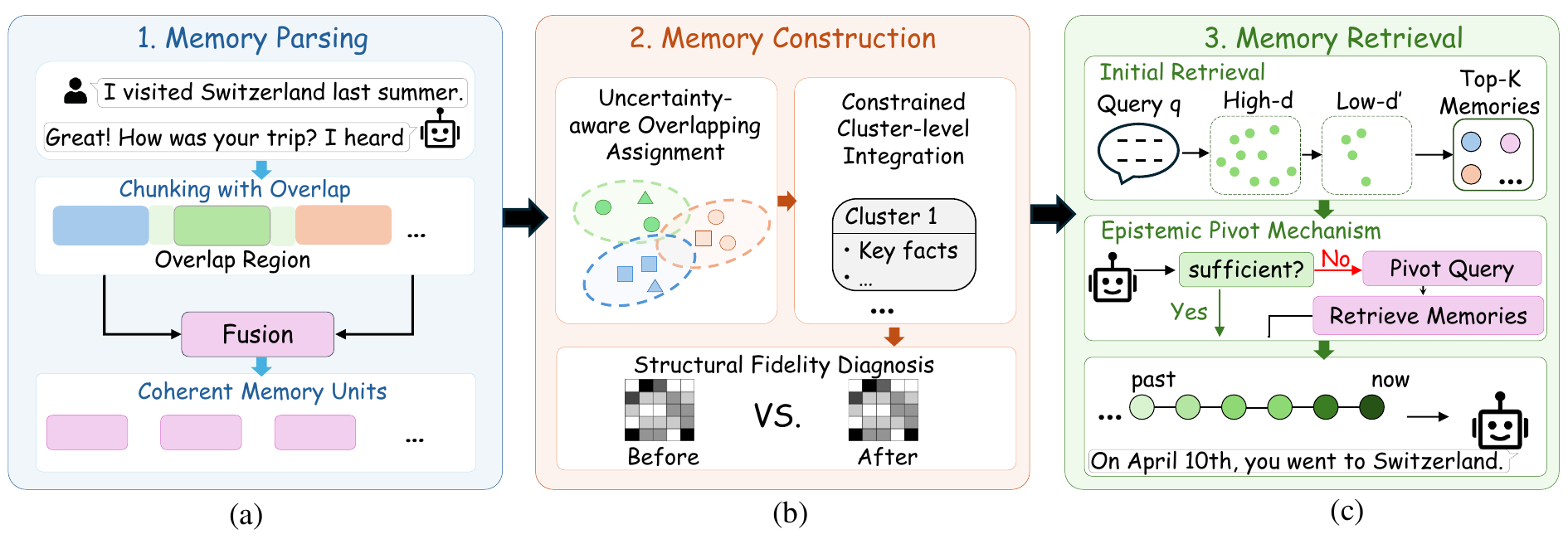} 
	\caption{Overview of Super-Mem. 
		(a) Memory parsing transforms long interaction histories into coherent memory units by fusing overlapping chunk regions. 
		(b) Memory construction organizes memory units through uncertainty-aware overlapping assignment and constrained cluster-level integration, followed by structural fidelity diagnosis before and after compression. 
		(c) Memory retrieval first performs lightweight coarse-to-fine retrieval and then uses the Epistemic Pivot Mechanism to complete missing evidence and assemble a time-ordered final context.}
	\label{overall_fig}
\end{figure*}

\section{Introduction}
Large language model agents often need to reuse information from extended interaction histories \cite{zhang2025survey,wang2024survey}. As these histories grow, retaining the complete record within the context window becomes impractical, while simply increasing the context length does not ensure that models can effectively use all available information \cite{liu2024lost,du2025context}. Current memory systems address this limitation by retaining compact representations of past interactions and retrieving relevant information when needed \cite{zhong2024memorybank,tan2025prospect,xu2025mem,salama2025meminsight}. Some systems improve this process through memory filtering, consolidation, and selective retention \cite{fang2025lightmem,zhang2026lightweight,chhikara2025mem0}, while others organize interactions into episodes, temporal structures, or dynamically linked memory units \cite{nan2025nemori,rasmussen2025zep,xu2025mem}.

However, \textbf{preserving relevant facts does not necessarily make them usable}: memory organization and compression can disrupt the temporal, entity, and event relations required to reconstruct multi-step evidence chains. Many long-term memory questions require evidence from different turns, such as an earlier plan, a subsequent change, and the reason for that change \cite{maharana2024evaluating,wulongmemeval}. During grouping and compression, related records may be assigned to different memory groups, while summaries may fail to preserve the connections among them. A retriever may therefore return memories that are individually relevant but insufficient to reconstruct the evidence needed for an answer. As shown in Table~\ref{LOCOMO_exp}, most methods perform markedly worse on Multi Hop questions than on other question types, indicating persistent difficulty in jointly using information distributed across memories. This problem is especially pronounced when a record contributes to multiple narrative threads, because compression may preserve its primary content while weakening secondary associations.

To address this issue, we propose \textbf{Super-Mem}, a memory framework that preserves useful relations while reducing the size of the interaction history. Super-Mem first uses the Stereoscopic Semantic Module to form complete
memory units from neighboring text chunks. Its Dynamic
Relational Organization module then estimates how strongly
each memory relates to different latent topics. Memories with
a clear topic remain in one group, while memories with uncertain assignments can enter a small number of relevant groups. This limited overlap allows an event to remain
available to several related topics without copying every memory repeatedly. Within each group, a constrained integration instruction preserves explicit entities, events,
times, and supporting records. We further introduce the Structural Fidelity Score to compare the distributions of transitions between memory groups before and after integration. During
retrieval, the Epistemic Pivot Mechanism checks whether the
initial context is sufficient and searches for a missing
memory when additional evidence is required.

We evaluate Super-Mem on LoCoMo \cite{maharana2024evaluating} and LongMemEval-S
\cite{wulongmemeval} with several models. On LoCoMo, Super-Mem obtains the best overall BLEU under all evaluated models and reaches 60.79 F1 and 54.97 BLEU with GPT-4o. On LongMemEval-S, it achieves the highest accuracy under both evaluated models, reaching 69.80\% with GPT-4o-mini and 78.60\% with GPT-4.1-mini. Removing Dynamic Relational Organization causes the largest performance drop, while controlled perturbations further show that answer quality generally declines as memory relations are increasingly disrupted. Super-Mem maintains a compact input context and competitive retrieval latency.

Our contributions are as follows:
\begin{itemize}
	\item we study a structural failure mode in long-term agent memory: organization and compression may preserve individual facts while disrupting the relations needed for multi-step queries, making relevant evidence difficult to retrieve and combine.
	
	\item We propose Super-Mem, whose Dynamic Relational Organization module uses limited overlapping assignment and constrained integration to keep related memories
	accessible across topics. We also introduce the Structural Fidelity Score to measure changes in memory relations caused by integration.
	
	\item Experiments on LoCoMo and LongMemEval-S show consistent gains across answer models, with clear improvements on questions that require information from
	several parts of the interaction history.
\end{itemize}

\section{Related Work}

\subsection{Long Term Memory Organization}

Existing agent memory systems address different stages of the
memory lifecycle. MemoryBank supports persistent interaction
histories through selective memory maintenance
\cite{zhong2024memorybank}. LightMem improves storage and
computational efficiency through memory filtering, consolidation,
and delayed updates \cite{fang2025lightmem,zhang2026lightweight},
while Nemori segments interaction streams into episodes and
adaptively distills salient information for long-term retention
\cite{nan2025nemori}. Other methods explicitly model relations
among memories. Zep organizes memories using a temporal knowledge
graph \cite{rasmussen2025zep}, whereas A-Mem dynamically creates
and updates links among memory units as new information arrives
\cite{xu2025mem}. These methods have achieved encouraging results
in determining what should be stored and how memory representations
should evolve. Super-Mem instead focuses on the subsequent assignment
and integration stage, where a memory may contribute to multiple
narrative threads. DRO retains selected secondary associations through
limited overlap, while SFS measures whether the resulting integration
preserves the transition patterns among memory groups.

\subsection{Adaptive Retrieval and Evidence Completion}

Adaptive retrieval methods improve access to external information through reasoning-guided search and evidence assessment. ReAct and IRCoT interleave reasoning with additional retrieval \cite{yao2022react,trivedi2023interleaving}. Self-RAG and Chain-of-Note use model feedback to evaluate or organize retrieved evidence \cite{asaiself,yu2024chain}, while Sufficient Context examines whether the available context is sufficient to answer a query \cite{jorensufficient}. These methods primarily control retrieval from an existing information store. In long-term agent memory, however, the initial results may be individually relevant yet omit evidence connected through earlier events, entities, or temporal relations. EPM addresses this problem by identifying the missing information from the retrieved context and expressing it as a pivot query. This query guides a targeted supplementary retrieval of complementary memories that were not captured by the initial search.

\section{Method}
\label{sec:method}

\subsection{Framework Overview}

Given an interaction history $\mathcal{H}$ and a query $q$, Super-Mem transforms the history into a compact context that retains evidence useful for answering $q$. Stereo-Sem parses overlapping dialogue windows and reconciles descriptions derived from the two contexts surrounding each window boundary. Dynamic Relational Organization (DRO) then groups the resulting memory units and integrates redundant records, while the Structural Fidelity Score (SFS) assesses whether this organization preserves the relations present in the source memories. When a query arrives, the retriever constructs an initial context, and the Epistemic Pivot Mechanism (EPM) performs one supplementary retrieval if a language model, following a structured prompt, determines that the available evidence is insufficient. Memory parsing and organization prepare the collection from $\mathcal{H}$; retrieval and evidence assessment operate on this collection for each query. The complete algorithmic procedure of Super-Mem is provided
in Appendix~A of the supplementary material.

\subsection{Parsing Memory from Overlapping Windows}

We divide $\mathcal{H}$ into $N$ overlapping windows \{$W_1,\ldots,W_N$\}. For adjacent windows $W_k$ and $W_{k+1}$, let $\Omega_k$ denote their shared text. Although overlap retains local context, processing the two windows independently can still fragment an event because the preceding and following contexts may reveal different causes, states, or outcomes. For each entity $e\in\mathcal{E}(\Omega_k)$, Stereo-Sem extracts one description from each contextual view, $\mathcal{S}^{L}_k(e)=\mathcal{S}(e\mid W_k)$ and $\mathcal{S}^{R}_k(e)=\mathcal{S}(e\mid W_{k+1})$, and reconciles them as
\begin{equation}
	\widehat{\mathcal{S}}_k(e)
	=\operatorname{LLM}\!\left(
	I_{\mathrm{fuse}};
	\mathcal{S}^{L}_k(e),\mathcal{S}^{R}_k(e)
	\right).
	\label{eq:stereo_fusion}
\end{equation}

The instruction $I_{\mathrm{fuse}}$ requires the model to retain explicit entities, events, temporal cues, and relations supported by the two views while removing duplicated content. Applying this operation to every shared region yields unified units for the window boundaries. Together with memories extracted from the remaining text, these units form the memory collection used in subsequent organization.

\subsection{Relational Memory Organization}

Organizing memory into semantic clusters makes a long history more compact, but clustering is not a neutral transformation. It determines which records remain connected before they are integrated. A memory that is strongly associated with one theme can be assigned without difficulty, whereas a memory located between several themes may connect otherwise separated events. Assigning such a memory to only one cluster can remove part of this connection; assigning every memory to multiple clusters, however, introduces unnecessary redundancy. The desired organization therefore requires selective overlap: additional associations should be retained only when the evidence for a unique assignment is weak.

DRO implements this principle through assignment uncertainty. Yet a plausible assignment rule alone does not ensure that the organized collection retains its original structure. Cluster integration rewrites multiple records into compact entries and can alter relations even when individual entities and facts remain present. SFS consequently evaluates the outcome of organization by comparing the semantic and temporal relation patterns before and after integration. In this formulation, DRO determines how relational evidence is retained, whereas SFS measures whether the resulting representation fulfills that objective.

Let $\mathcal{M}=\{m_i\}_{i=1}^{n}$ be the collection parsed from $\mathcal{H}$, where $m_i=(\mathcal{S}_i,\mathbf{v}_i,\tau_i)$ contains a textual description, its embedding $\mathbf{v}_i=f_{\mathrm{emb}}(\mathcal{S}_i)$, and a timestamp $\tau_i$. We fit a Gaussian mixture with $K$ components to the embeddings in $\mathcal{M}$ and denote the posterior responsibility of component $k$ for $m_i$ by $\gamma_{ik}=p(z_i=k\mid\mathbf{v}_i)$.

We quantify the ambiguity of each assignment using normalized entropy and compare it with the mean ambiguity of the memory collection:
\begin{equation}
	u_i=-\frac{1}{\ln K}\sum_{k=1}^{K}\gamma_{ik}\ln\gamma_{ik},
	\qquad
	\bar{u}=\frac{1}{n}\sum_{i=1}^{n}u_i.
	\label{eq:assignment_uncertainty}
\end{equation}

A high value of $u_i$ indicates that the embedding of
$m_i$ is not strongly associated with a single component.
Such ambiguity often occurs when a memory contains entities,
events, or temporal cues shared by several narrative threads.
We therefore treat assignment uncertainty as a signal that
secondary topic associations may be useful.

Given a minimum responsibility $\delta$ and an overlap budget $r$, DRO assigns each memory according to
\begin{equation}
	\mathcal{A}(m_i)=
	\begin{cases}
		\{\arg\max_k\gamma_{ik}\}, & u_i<\bar{u},\\[3pt]
		\operatorname{Top}_{r}\{k:\gamma_{ik}>\delta\}, & u_i\geq\bar{u}.
	\end{cases}
	\label{eq:overlap_assignment}
\end{equation}

Memories with lower ambiguity retain only their most likely assignment, while memories with higher ambiguity may retain up to $r$ plausible associations whose responsibilities exceed $\delta$. Each component induces a cluster $\mathcal{C}_k=\{m_i:k\in\mathcal{A}(m_i)\}$. Thus, the degree of overlap is adaptively determined by the uncertainty associated with each memory.

For each cluster $\mathcal{C}_k$, a language model follows an instruction $I_{\mathrm{int}}$ to consolidate redundant records into one or more entries. The instruction preserves explicit entities, events, timestamps, and relations supported by the source memories. An inferred relation is retained only when it is supported by multiple records in the cluster. This process reduces repetition without forcing all records into a single summary.

We represent the relation between two source memories using an affinity that combines semantic similarity and temporal proximity:
\begin{equation}
	w_{ij}=\exp\!\left(\frac{\cos(\mathbf{v}_i,\mathbf{v}_j)}{T}\right)
	\exp\!\left(-\frac{|\tau_i-\tau_j|}{\lambda}\right),
	\label{eq:memory_affinity}
\end{equation}
where $T$ controls the concentration of semantic similarity and $\lambda$ controls temporal decay. Suppose cluster $k$ contains $n'_k$ entries after integration, and let $\widehat{w}_{ka,lb}$ denote the corresponding affinity between entry $a$ in cluster $k$ and entry $b$ in cluster $l$. We aggregate the affinities at the cluster level and normalize each row to obtain a relation distribution:
\begin{equation}
	\begin{aligned}
		A^{\mathrm{src}}_{kl}
		&=\sum_i\sum_j\gamma_{ik}\gamma_{jl}w_{ij},\\
		A^{\mathrm{int}}_{kl}
		&=\frac{1}{n'_k n'_l}
		\sum_{a=1}^{n'_k}\sum_{b=1}^{n'_l}\widehat{w}_{ka,lb},\\
		P^{s}_{k\rightarrow l}
		&=\frac{A^{s}_{kl}}{\sum_{l'=1}^{K}A^{s}_{kl'}},
		\quad s\in\{\mathrm{src},\mathrm{int}\}.
	\end{aligned}
	\label{eq:transition_distributions}
\end{equation}

Here, $P^s_k$ describes how cluster $k$ relates to the other clusters in representation $s$. SFS measures the consistency of these distributions:
\begin{equation}
	\operatorname{SFS}
	=1-\frac{1}{K\ln 2}\sum_{k=1}^{K}
	\operatorname{JS}\!\left(
	P^{\mathrm{src}}_{k}\parallel P^{\mathrm{int}}_{k}
	\right).
	\label{eq:sfs}
\end{equation}

SFS lies in $[0,1]$, with a larger value indicating that integration causes less relational drift. We use SFS to compare organization configurations under the same bound on the number of clusters and the same retrieval budget. Its relationship with downstream performance is examined in the analysis section.

SFS is used as an offline diagnostic metric and does not
participate in query-time retrieval or answer generation.
It allows organization configurations with comparable cluster
and retrieval budgets to be evaluated according to the
relational drift introduced by integration.

\subsection{Memory Retrieval and Evidence Assessment}

Retrieval is performed over the integrated memory entries
produced by DRO. Because bridge memories may contribute to
multiple clusters, their supported facts can remain present
in more than one cluster-level context. Before the final
context is assembled, entries derived from the same source
evidence are deduplicated, while distinct cluster-specific
descriptions are retained when they contribute complementary
relations.

A fixed random matrix $\mathbf{R}\in\mathbb{R}^{d'\times d}$ projects the memory and query embeddings into a space of dimension $d'<d$ \cite{indyk1998approximate,johnson1984extensions}. Similarity in the projected space is used to retain a candidate set $\mathcal{B}$ of size $M$. Super-Mem then computes cosine similarity with the original embeddings for candidates in $\mathcal{B}$, selects the $K_r$ most relevant memories, and arranges them in temporal order. The projection is used only to generate candidates; final relevance is determined in the original embedding space.

Let $X_0$ be the context returned by the initial retrieval. EPM presents $q$ and $X_0$ to a language model together with a judging instruction $I_{\mathrm{judge}}$. Following the prompt, the model reports a sufficiency state $S$, describes the missing evidence as $\Delta$, and provides a confidence score $s\in[0,1]$:
\begin{equation}
	\begin{aligned}
		(S,\Delta,s)
		&=\operatorname{LLM}\!\left(I_{\mathrm{judge}};q,X_0\right),\\
		b
		&=\mathbb{I}\!\left[
		S=\mathrm{insufficient}\ \lor\ 1-s>\eta
		\right].
	\end{aligned}
	\label{eq:epistemic_pivot}
\end{equation}

When $b=1$, $\Phi$ converts $(q,X_0,\Delta)$ into a pivot query that preserves the intent of $q$ while targeting the missing evidence. EPM performs one supplementary retrieval, removes duplicated results when merging them with $X_0$, and restores temporal order. When $b=0$, the initial context is used directly after temporal ordering. The sufficiency judgment is obtained through prompting and requires no separately trained discriminator; limiting EPM to one supplementary search also bounds its retrieval cost.

\begin{table*}[bt]
	\centering
	\setlength{\tabcolsep}{3.5pt}
	\renewcommand{\arraystretch}{1.1}
	\resizebox{\textwidth}{!}{%
		\begin{tabular}{ll|cc|cc|cc|cc|cc|cc|c}
			\toprule
			\multirow{3.4}{*}{\textbf{Model}} & \multirow{3.4}{*}{\textbf{Method}}
			& \multicolumn{10}{c|}{\textbf{Category}} & \multicolumn{3}{c}{Overall} \\
			\cmidrule(lr){3-12}\cmidrule(lr){13-15}
			& &
			\multicolumn{2}{c|}{Multi Hop} &
			\multicolumn{2}{c|}{Temporal} &
			\multicolumn{2}{c|}{Open Domain} &
			\multicolumn{2}{c|}{Single Hop} &
			\multicolumn{2}{c|}{Adversarial} &
			\multicolumn{2}{c|}{Overall} & Token \\
			& & 
			F1 & BLEU & F1 & BLEU & F1 & BLEU & F1 & BLEU & F1 & BLEU & F1 & BLEU & Length \\
			\midrule
			
			\multirow{7}{*}{GPT-4o-mini} 
			& MemGPT
			& 26.65 & 17.72 & 25.52 & 19.44 & 9.15 & 7.44 & 41.04 & 34.34 & 43.29 & 42.73 & 35.45 & 30.16 & 16,977 \\
			& Zep
			& 27.5 & 19.3 & 44.8 & 38.1 & 22.9 & 15.7 & 39.7 & 33.7 & 52.6 & 47.7 & 40.88 & 34.64 & 2,247 \\
			& A-Mem
			& 27.02 & 20.09 & 45.85 & 36.67 & 12.14 & 12.00 & 44.65 & 37.06 & 50.03 & 49.47 & 41.98 & 36.16 & 2,520 \\
			& LightMem$_{\text{ICLR}}$
			& \underline{37.24} & \underline{27.02} & 55.35 & 41.66 & \underline{23.28} & \underline{18.29} & 50.00 & 40.65 & 76.86 & \underline{71.56} & 53.79 & \underline{44.74} & 1,023 \\
			& LightMem$_{\text{ACL}}$
			& 28.45 & 21.37 & 45.93 & 37.91 & 13.75 & 13.06 & 46.13 & 37.52 & 52.30 & 51.30 &43.41  &37.20  & 1,244 \\
			& Nemori
			& 35.6 & 25.6 & \underline{56.7} & \underline{46.6} & 20.8 & 15.1 & \textbf{54.4} & \underline{43.2} & \underline{80.1} & 62.0 & \underline{56.25} & 44.11 & 2,745 \\
			& \textbf{Super-Mem}
			& \textbf{41.62} & \textbf{31.51} & \textbf{57.52} & \textbf{47.65} & \textbf{26.78} & \textbf{21.63} & \underline{52.64} & \textbf{44.10} & \textbf{85.61} & \textbf{85.43} & \textbf{58.02} & \textbf{51.08} & 1,070 \\
			
			\cmidrule(lr){1-15}
			
			\multirow{7}{*}{GPT-4o}
			& MemGPT
			& 30.36 & 22.83 & 17.29 & 13.18 & 12.24 & 11.87 & \textbf{60.16} & \textbf{53.35} & 34.96 & 34.25 & 41.02 & 36.23 & 16,987 \\
			& Zep
			& 34.4 & 23.1 & 30.9 & 24.3 & 20.2 & 17.4 & 53.2 & 47.9 & 62.6 & 59.1 & 47.44 & 41.60 & 2,119 \\
			& A-Mem
			& 32.86 & 23.76 & 39.41 & 31.23 & 17.10 & 15.84 & 48.43 & 42.97 & 36.35 & 35.53 & 40.53 & 35.36 & 1,216 \\
			& LightMem$_{\text{ICLR}}$
			& \underline{42.11} & \underline{31.29} & \textbf{57.34} & 44.74 & \underline{22.19} & \underline{17.54} & 53.64 & 42.47 & 74.47 & \underline{72.33} & 55.76 & 46.75 & 1,019 \\
			& LightMem$_{\text{ACL}}$
			& 33.12 & 24.66 & 41.08 & 32.33 & 18.79 & 16.93 & 48.16 & 43.74 & 43.64 & 41.48 & 42.45 & 37.38 & 1,263 \\
			& Nemori
			& 39.7 & 28.9 & 55.8 & \underline{47.3} & \textbf{23.2} & 17.2 & 56.4 & 46.1 & \underline{81.4} & 70.9 & \underline{57.94} & \underline{48.02} & 1,446 \\
			& \textbf{Super-Mem}
			& \textbf{44.36} & \textbf{33.87} & \underline{56.65} & \textbf{47.75} & 21.93 & \textbf{17.84} & \underline{57.16} & \underline{50.92} & \textbf{89.38} & \textbf{89.14} & \textbf{60.79} & \textbf{54.97} & 1,022 \\
			
			\cmidrule(lr){1-15}
			
			\multirow{7}{*}{GPT-4.1-mini}
			& MemGPT
			& 17.72 & 16.02 & 19.44 & 16.54 & 11.29 & 10.18 & 25.59 & 24.25 & 57.44 & 51.83 & 29.94 & 27.35 & 16,478 \\
			& Zep
			& 30.5 & 20.4 & 23.9 & 20.0 & 24.2 & 19.3 & 45.5 & 40.0 & 60.4 & 54.8 & 42.20 & 36.31 & 2,894 \\
			& A-Mem
			& 25.06 & 17.32 & 51.01 & 44.75 & 13.22 & 14.75 & 41.02 & 36.99 & 54.11 & 48.28 & 41.96 & 36.91 & 3,061 \\
			& LightMem$_{\text{ICLR}}$
			& \underline{42.98} & \underline{33.14} & \underline{56.17} & 44.08 & 25.65 & \underline{19.95} & 55.88 & 43.79 & 70.89 & 69.43 & 56.00 & 46.93 & 1,074 \\
			& LightMem$_{\text{ACL}}$
			& 28.90&20.87&38.98&31.04&16.23&14.91&44.24&42.22&41.26&38.56 & 39.19 & 35.24 & 1,097 \\
			& Nemori
			& 41.7 & 31.9 & \textbf{57.7} & \textbf{50.2} & \underline{25.8} & 19.3 & \textbf{58.8} & \underline{51.5} & \textbf{83.0} & \underline{75.1} & \underline{60.03} & \underline{52.25} & 2,771 \\
			& \textbf{Super-Mem}
			& \textbf{46.23} & \textbf{37.68} & 55.91 & \underline{47.85} & \textbf{28.97} & \textbf{22.16} & \underline{58.25} & \textbf{52.71} & \underline{81.80} & \textbf{81.54} & \textbf{60.04} & \textbf{54.79} & 2,200 \\
			
			\bottomrule
		\end{tabular}%
	}
	\caption{Performance comparison of Super-Mem and baseline memory methods on LoCoMo with three models. Token Length denotes the average number of input tokens to the final answer generator. LightMem$_{\text{ICLR}}$ and LightMem$_{\text{ACL}}$ denote two independently proposed methods sharing the same name. Best and second-best results are shown in \textbf{bold} and \underline{underline}, respectively.}
	\label{LOCOMO_exp}
\end{table*}

\section{Experiments}

\subsection{Datasets and Evaluation}
We evaluate Super-Mem on two long-term conversational memory benchmarks: LoCoMo~\cite{maharana2024evaluating} and LongMemEval-S~\cite{wulongmemeval}. LoCoMo contains approximately 300 dialogue turns and 9K tokens per conversation, while LongMemEval-S comprises 500 questions, each paired with approximately 50 sessions and an average context length of 115K tokens. Detailed dataset statistics and the SFS-based tuning of $K_{\max}$, $\delta$, and $r$ are provided in Appendix~B.

We compare Super-Mem with representative and recent memory baselines~\cite{packer2023memgpt,zhong2024memorybank,chhikara2025mem0}, including Zep~(arXiv~2025) \cite{rasmussen2025zep}, LightMem~(ICLR~2026) \cite{fang2025lightmem}, LightMem~(ACL~2026)~\cite{zhang2026lightweight}, and Nemori~(ACL~2026) \cite{nan2025nemori}, with further details provided in Appendix~C. Performance comparisons with other RAG systems \cite{lewis2020retrieval,jimenez2024hipporag} are reported in Appendix F. Details of the experimental settings and prompts are reported in Appendix~A and Appendix~D. For results reported as LLM Accuracy, we use GPT-4o
as a unified automatic evaluator.

\subsection{Experimental Results}
\paragraph{LoCoMo} Table~\ref{LOCOMO_exp} reports the results on LoCoMo across three answer-generation models. Super-Mem achieves the best overall F1 and BLEU in all settings. Compared with Nemori, it improves overall F1/BLEU by 1.77/6.97 points with GPT-4o-mini and 2.85/6.95 points with GPT-4o. With GPT-4.1-mini, it reaches 60.04 F1 and 54.79 BLEU, yielding gains of 0.01 and 2.54 points, respectively.

The gains are most pronounced on Multi Hop questions, where Super-Mem consistently ranks first. Relative to the strongest baseline for each metric, it improves F1 by 4.38, 2.25, and 3.25 points and BLEU by 4.49, 2.58, and 4.54 points under the three models, respectively. Although some baselines remain competitive on other question types, Super-Mem also achieves the best Adversarial BLEU across all settings. These results indicate that preserving semantic--temporal and cross-topic relations supports multi-step evidence recovery while maintaining compact contexts. These gains are obtained with average context lengths of 1,070, 1,022, and 2,200 tokens under GPT-4o-mini, GPT-4o, and GPT-4.1-mini, respectively. These contexts are substantially shorter than those used by MemGPT and remain comparable to other compact memory baselines.

\paragraph{LongMemEval-S}
Table~\ref{tab:longmemeval_category_results} reports the accuracy of different memory methods across six question categories on LongMemEval-S. Super-Mem achieves the highest overall accuracy under both backbone models, reaching 69.80\% with GPT-4o-mini and 78.60\% with GPT-4.1-mini. These results exceed the strongest baselines by 3.20 and 7.60 percentage points, respectively. At the category level, Super-Mem obtains the highest Multi-session and Single-session Assistant accuracy under both models. With GPT-4o-mini, it also ties for the best Single-session Preference result and for the second-best Single-session User result. With GPT-4.1-mini, Super-Mem achieves the highest Knowledge-update accuracy and ties for the best Single-session User result.

\begin{table*}[t]
	\centering
	\renewcommand{\arraystretch}{1.3}
	\resizebox{\textwidth}{!}{%
		\begin{tabular}{c|l|ccccccc}
			\toprule
			\textbf{Model}
			& \textbf{Method}
			& \makecell{\textbf{Single-session}\\ \textbf{Preference}}
			& \makecell{\textbf{Single-session}\\ \textbf{Assistant}}
			& \makecell{\textbf{Temporal}\\ \textbf{Reasoning}}
			& \textbf{Multi-session}
			& \textbf{Knowledge-update}
			& \makecell{\textbf{Single-session}\\ \textbf{User}}
			& \textbf{Overall} \\
			\midrule
			\multirow{7}{*}{\rotatebox[origin=c]{90}{\textbf{4o-mini}}}
			& Full-context
			& 36.67\%
			& 46.43\%
			& 33.83\%
			& 44.87\%
			& 45.36\%
			& 77.14\%
			& 46.21\% \\
			
			& A-MEM
			& 40.00\%
			& 53.57\%
			& 47.37\%
			& 48.87\%
			& 64.10\%
			& \underline{90.00\%}
			& 56.60\% \\
			
			& Nemori
			& 46.67\%
			& \underline{82.14\%}
			& \underline{62.41\%}
			& 51.88\%
			& 62.82\%
			& 88.57\%
			& 64.60\% \\
			
			& Zep
			& \underline{53.33\%}
			& 75.00\%
			& 54.14\%
			& 47.37\%
			& \underline{74.36\%}
			& \textbf{92.86\%}
			& 63.20\% \\
			
			& LightMem$_{\text{ICLR}}$
			& \textbf{66.67\%}
			& 32.14\%
			& \textbf{66.92\%}
			& \underline{66.17\%}
			& \textbf{75.64\%}
			& 84.29\%
			& \underline{66.60\%} \\
			
			& LightMem$_{\text{ACL}}$
			& 50.00\%
			& 60.71\%
			& 51.13\%
			& 42.11\%
			& 60.26\%
			& 74.29\%
			& 54.40\% \\
			
			& \textbf{Super-Mem}
			& \textbf{66.67\%}
			& \textbf{83.93\%}
			& 53.38\%
			& \textbf{67.67\%}
			& \underline{74.36\%}
			& \underline{90.00\%}
			& \textbf{69.80\%} \\
			
			\midrule
			
			\multirow{7}{*}{\rotatebox[origin=c]{90}{\textbf{4.1-mini}}}
			& Full-context
			& 56.67\%
			& 41.07\%
			& 31.58\%
			& 46.62\%
			& 43.59\%
			& 80.00\%
			& 46.80\% \\
			
			& A-MEM
			& 46.67\%
			& 57.14\%
			& 58.65\%
			& 52.63\%
			& 69.23\%
			& 88.57\%
			& 62.00\% \\
			
			& Nemori
			& 66.67\%
			& \underline{80.36\%}
			& 72.18\%
			& 55.64\%
			& 75.64\%
			& 87.14\%
			& \underline{71.00\%} \\
			
			& Zep
			& 53.33\%
			& \underline{80.36\%}
			& 65.41\%
			& 59.40\%
			& 73.08\%
			& \textbf{92.86\%}
			& 69.80\% \\
			
			& LightMem$_{\text{ICLR}}$
			& \underline{76.67\%}
			& 28.57\%
			& \textbf{84.21\%}
			& \underline{60.90\%}
			& \underline{76.92\%}
			& \underline{90.00\%}
			& \underline{71.00\%} \\
			
			& LightMem$_{\text{ACL}}$
			& 66.67\%
			& 75.00\%
			& 61.65\%
			& 45.86\%
			& 69.23\%
			& 77.14\%
			& 62.60\% \\
			
			& \textbf{Super-Mem}
			& \textbf{83.33\%}
			& \textbf{89.29\%}
			& \underline{73.68\%}
			& \textbf{69.17}\%
			& \textbf{80.77\%}
			& \textbf{92.86\%}
			& \textbf{78.60\%} \\
			
			\bottomrule
		\end{tabular}%
	}
	\caption{
		LLM accuracy comparison of different memory methods across the six
		LongMemEval-S categories using GPT-4o-mini and GPT-4.1-mini. LightMem$_{\text{ICLR}}$ and LightMem$_{\text{ACL}}$ denote two independently proposed methods sharing the same name. The best and second-best results within each model setting are
		highlighted in \textbf{bold} and \underline{underlined}, respectively.
	}
	\label{tab:longmemeval_category_results}
	
\end{table*}

\section{Analyses}

\subsection{Analysis of SFS}
To verify whether SFS effectively reflects the degree of structural preservation in memory structures, we designed three perturbation probes: temporal perturbation, semantic perturbation, and cluster structural perturbation, with a defined perturbation intensity $p$. Further details are provided in Appendix~E.

As shown in Figure~\ref{SFS_analysis_fig}, several key insights can be derived.

(i) Both SFS and F1 decrease with increasing perturbation intensity, showing a consistent association between structural changes and answer quality.

(ii) Among these three types, cluster structural perturbation exerts the most significant impact. This is because the content carried by integrated nodes becomes mixed with irrelevant information, leading to a global shift in inter-cluster connection patterns. In contrast, temporal or semantic perturbations primarily involve local disturbances to a single factor within established cluster partitions, resulting in relatively limited structural shifts. 

(iii) In the high-perturbation interval, the decline in SFS and F1 exhibits a marginal effect, indicating that once the structure is disrupted to a certain extent, the system is increasingly dominated by non-structural pathways, such as completion strategies and model priors.
\begin{figure}[t]
	\centering
	\includegraphics[width=\linewidth]{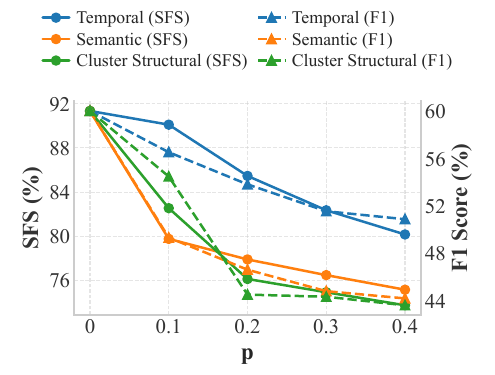} 
	\caption{Using the GPT-4.1-mini model and the LoCoMo dataset, the SFS and its downstream tasks F1 were analyzed for three perturbation probes, where $p$ represents different perturbation intensities.
	}
	\label{SFS_analysis_fig}
\end{figure}

\subsection{Cost-Efficiency Analysis}
\begin{figure}[t]
	\centering
	\includegraphics[width=\linewidth]{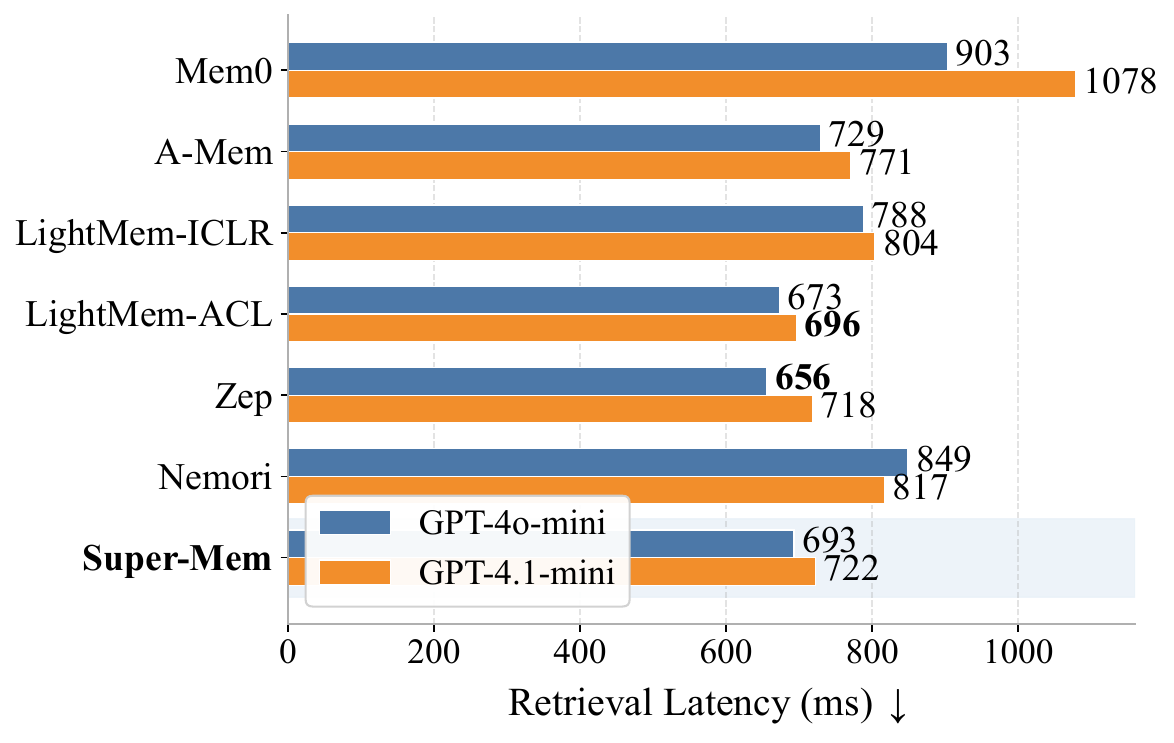}
	\caption{Average retrieval latency of different memory methods on LongMemEval-S under GPT-4o-mini and GPT-4.1-mini. Lower values indicate faster retrieval. The shaded region highlights Super-Mem, and bold values denote the lowest average latency under each model.}
	\label{fig:retrieval_latency}
\end{figure}

\begin{figure}[t]
	\centering
	\includegraphics[width=\linewidth]{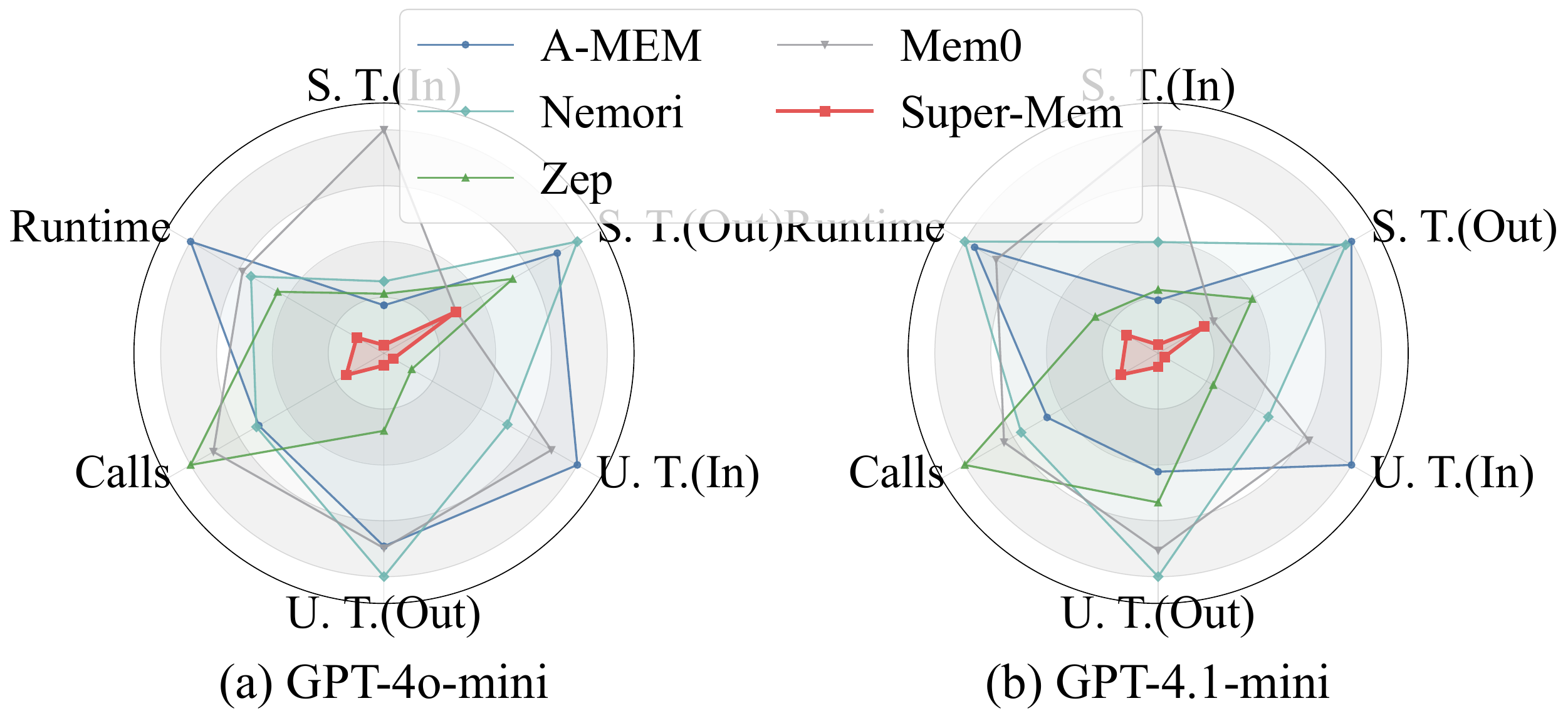} 
	\caption{Overhead comparison of Super-Mem relative to other baselines on the LoCoMo dataset. In the figure, S.T.(In/Out) denotes the number of summary tokens in the input and output, and U.T.(In/Out) denotes the number of update tokens. All values are normalized. A smaller radar-chart area indicates lower cost.
	}
	\label{cost_fig}
\end{figure}

Figures~\ref{fig:retrieval_latency} and~\ref{cost_fig} evaluate two complementary aspects of Super-Mem's efficiency. Figure~\ref{fig:retrieval_latency} reports the retrieval latency on LongMemEval-S. Super-Mem requires 693\,ms with GPT-4o-mini and 722\,ms with GPT-4.1-mini, ranking among the three fastest methods under both settings. Although it does not achieve the lowest latency, its results remain close to the fastest baselines and are consistently lower than those of Mem0, A-Mem, and Nemori.

Figure~\ref{cost_fig} further compares the normalized system overhead on LoCoMo in terms of summary tokens, update tokens, model calls, and runtime. LightMem$_{\text{ICLR}}$ and LightMem$_{\text{ACL}}$ are excluded from this comparison because them employ auxiliary models beyond the backbone LLM, making its overall cost not directly comparable under our backbone-controlled setting. Super-Mem exhibits the smallest radar area with both GPT-4o-mini and GPT-4.1-mini, indicating a favorable overall cost profile across the evaluated dimensions. In comparison, A-Mem and Mem0 incur larger update-token and runtime costs, while Nemori and Mem0 require more model calls or longer execution time.

These results are consistent with the compact memory organization and lightweight retrieval design of Super-Mem. DRO consolidates fragmented and redundant records into cluster-level memory nodes, reducing repeated updates over raw memories and lowering update-token costs. The random-projection retriever narrows the candidate set before exact matching, helping maintain competitive query-time latency. Although EPM may invoke an additional evidence-completion step, it is activated only when the initial context is judged insufficient. The consistent patterns across both backbone models indicate that the observed efficiency is primarily attributable to the memory architecture, independent of the choice of answer model.

\subsection{Hyperparameter Analysis}
\begin{figure}[t]
	\centering
	\includegraphics[width=\linewidth]{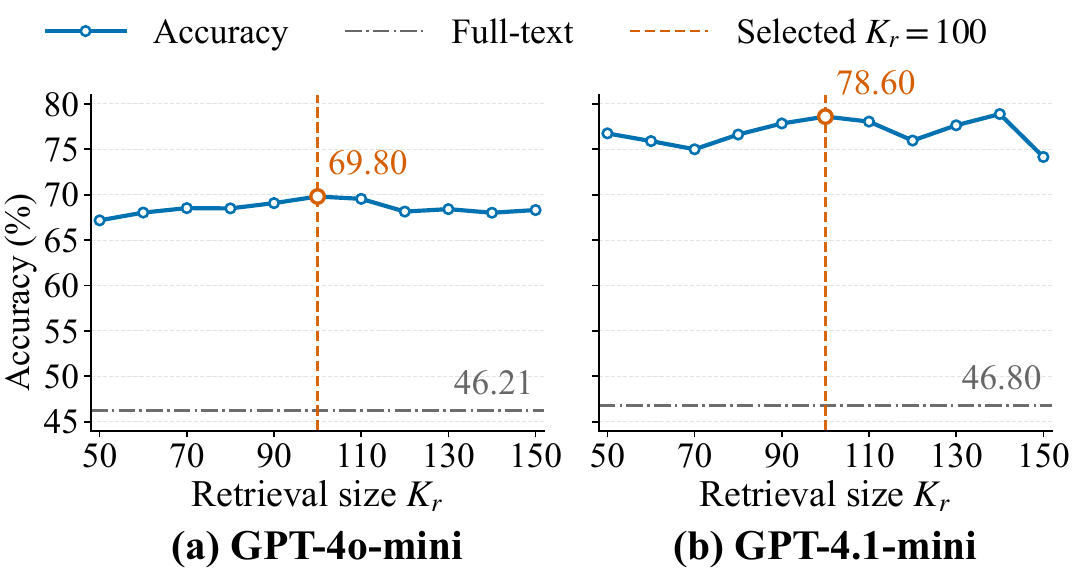} 
	\caption{Performance of the agent on the LongMemEval-S dataset across different retrieval $K_r$ values. Full-text indicates using the entire original text as the context.
	}
	\label{K_ablation_fig}
\end{figure}

Super-Mem augments the prompt with $K_r$ retrieved memories. Figure~\ref{K_ablation_fig} shows that performance saturates around $K_r=100$: GPT-4o-mini improves from about 67\% at $K_r=50$ to about 67\% at $K_r=100$, while larger values bring no consistent gains. GPT-4.1-mini exhibits the same trend, with increased variance when $K_r$ is further enlarged. This suggests that excessive retrieval introduces redundant or noisy evidence and increases context cost \cite{jin2025long,chen2025swe,du2025context}. We therefore set $K_r=100$ by default, which achieves a favorable accuracy--cost trade-off and remains above the full-context baseline.

\section{Ablation Study}
To examine the impact of different components in Super-Mem, we conduct an ablation study to quantify the contribution of each key component. The results summarized in Table~\ref{ablation_tab} yield several key insights.

\paragraph{The effectiveness of DRO}
Super-Mem’s gains are primarily attributable to its structure-preserving integration and explicit connectivity modeling. Under GPT-4.1-mini on LoCoMo, the full model reaches 82.44, whereas removing DRO causes performance to drop to 57.00, representing the largest degradation. This trend remains consistent across all four dataset--backbone settings, where removing DRO reduces accuracy by 16.24--26.19 points, substantially exceeding the degradation caused by removing either EPM or Stereo-Sem. This result is consistent with the motivation that memory organization is important for recovering evidence distributed across multiple turns. Directly verifying whether individual facts are retained while their relations are lost would require further analyses of retrieval results and memory structure.
We also provide a fine-grained ablation of the global mean uncertainty gate in Appendix~F, further validating its role in DRO's uncertainty-aware overlap assignment.

\paragraph{DRO and Stereo-Sem exhibit clear complementarity} DRO provides a structured candidate space for multi-hop retrieval after compression via cluster-level integration and explicit connectivity modeling, which determines whether the system can recall key nodes relevant to cross-temporal dependencies. In contrast, Stereo-Sem targets semantic boundary issues induced by chunking and overlap in long histories, strengthening cross-chunk semantic consistency along the retrieval pipeline and reducing the risk of fragmented candidates that are individually relevant yet chain-incoherent. Correspondingly, removing Stereo-Sem reduces performance from 82.44 to 74.63, indicating that even with structured recall capability, semantic alignment remains necessary for recovering cross-temporal causal chains. Conversely, without DRO, retaining the semantic alignment mechanism is insufficient to compensate for the degraded candidate quality caused by missing structure. Together, these findings suggest that the two modules address distinct sources of error—structural retrievability and semantic coherence—and must be used jointly to support stable reasoning.

\begin{table}[htb]
	\centering
	\resizebox{\linewidth}{!}{%
		\begin{tabular}{@{}ccccccc@{}}
			\toprule
			\multicolumn{3}{c}{{\textbf{Module}}} & 
			\multicolumn{2}{c}{{\textbf{LoCoMo}}} & 
			\multicolumn{2}{c}{{\textbf{LongMemEval-S}}} \\
			\cmidrule(r){1-3} \cmidrule(lr){4-5} \cmidrule(l){6-7}
			DRO & EPM &Stereo-Sem &
			4o-mini & 4.1-mini & 
			4o-mini & 4.1-mini \\
			\midrule
			\checkmark&\checkmark&\checkmark &76.26 & 82.44&69.80 &78.60  \\
			&\checkmark& \checkmark &50.07  &57.00  &52.93  &62.36 \\
			\checkmark& &\checkmark &74.28  &80.97 &65.07  &74.22  \\
			\checkmark&\checkmark &  &67.93  & 74.63 &60.33 &68.49  \\
			\bottomrule
		\end{tabular}%
	}
	\caption{Ablation study of Super-Mem across different datasets and backbone models. All scores are LLM accuracy (\%); higher is better.}
	\label{ablation_tab}
\end{table}

\section{Conclusion}
We presented Super-Mem, a structure-preserving framework for
long-term agent memory combining coherent parsing, overlapping
organization, and adaptive retrieval. SFS quantifies relational
drift during integration. Experiments on LoCoMo and LongMemEval-S
show improved answer quality across backbone models with compact
contexts and competitive retrieval latency. Ablation and
perturbation studies support relational organization and associate
greater structural drift with lower answer quality.

\appendix

\section{A.~Implementation Details}
\subsection{SFS-driven Hyperparameter Selection for DRO}
\label{app:dream_tuning}

Our implementation instantiates the probabilistic soft-assignment.
Accordingly, the symbols in the main paper correspond to the following implementation parameters:
\begin{itemize}
	\item \textbf{$K$ (active clusters)} is the effective number of mixture clusters activated by DRO.
	\item \textbf{$\delta$ (minimum confidence threshold)} corresponds to soft threshold.
	It determines the candidate set $\{k\mid \gamma_{ik}>\delta\}$ used when a memory is high-uncertainty.
	\item \textbf{$r$ (overlap budget)} corresponds to overlap budget.
	It limits multi-cluster membership via $\mathrm{Top}$-$r(\cdot)$.
\end{itemize}

We tune $(K_{\max}, \delta, r)$ on a held-out development set by maximizing the average Structural Fidelity Score (SFS):
\[
(K_{\max}^*, \delta^*, r^*)
=\arg\max_{(K_{\max},\delta,r)\in\mathcal{G}}
\ \mathbb{E}\big[\mathrm{SFS}(K_{\max},\delta,r)\big].
\]
All tuning is performed offline, and the selected configuration is fixed for all downstream evaluations.

We directly perform grid search within the following predefined ranges:
\[
K_{\max}\in\{16,32,48,64\},\qquad
\]
\[
\delta\in\{0.05,0.10,0.15,0.20,0.25\},\qquad
r\in\{1,2,3\}.
\]
These ranges cover the core design trade-off of DRO: a more conservative setting (larger $\delta$, smaller $r$, smaller $K_{\max}$) reduces overlap and redundancy, while a more permissive setting (smaller $\delta$, larger $r$, larger $K_{\max}$) retains more cross-topic bridging memories at the cost of potentially introducing noisy candidates.

We conduct SFS-driven grid search for the three DRO hyperparameters $(K_{\max},\delta,r)$ on \textsc{LoCoMo} and \textsc{LongMemEval}, respectively.
For each dataset, we evaluate all candidate configurations on the development split and select the one that maximizes the average SFS.
The selected hyperparameters are then fixed for all downstream experiments on the corresponding dataset.
Table~\ref{tab:dream_tuning_locomo_longmemeval} summarizes the best configurations returned by grid search.

\begin{figure*}[t]
	\centering
	\includegraphics[width=\textwidth]{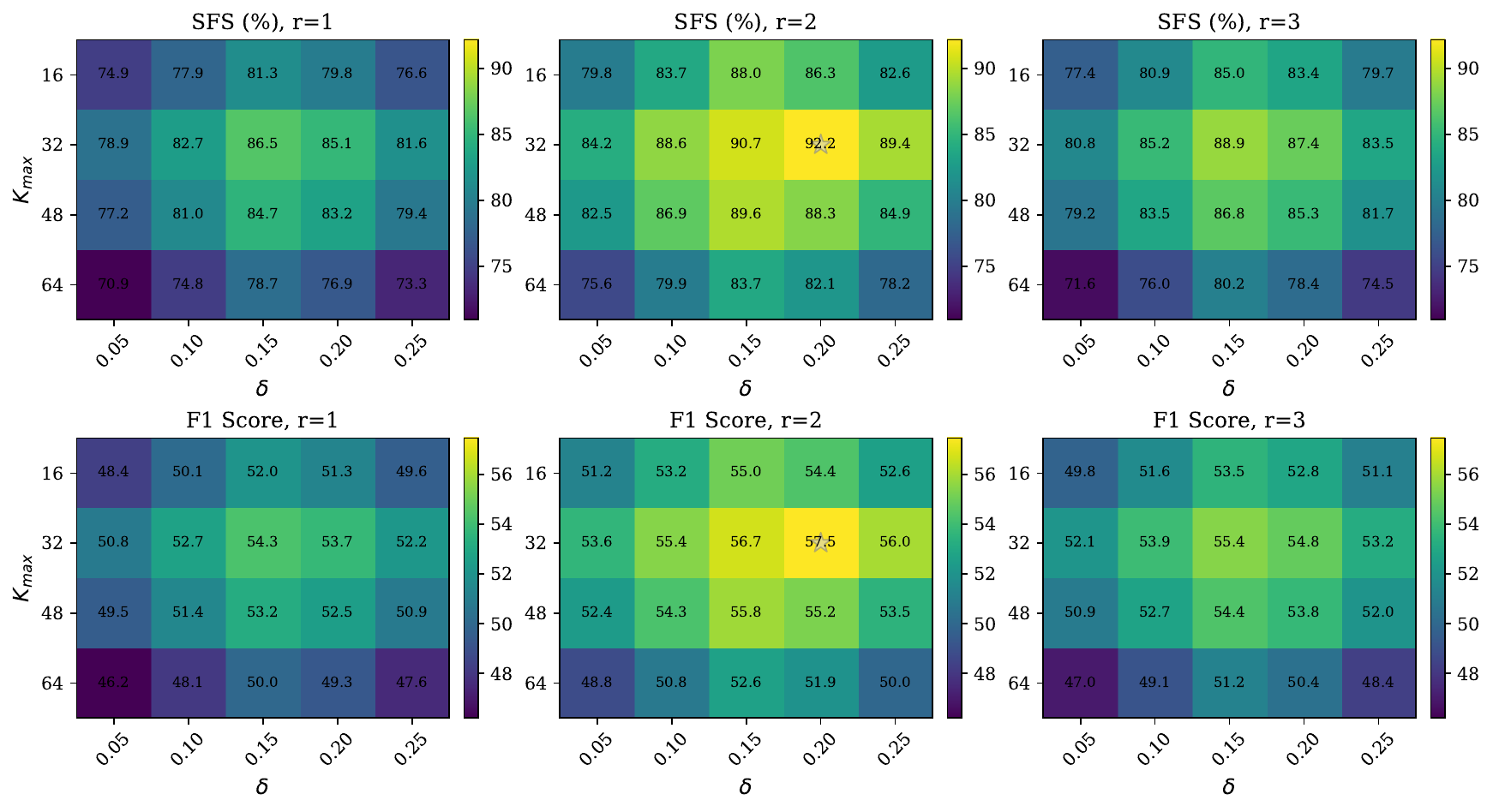}
	\caption{Pairwise DRO hyperparameter effects on SFS and F1 Score.}
	\label{fig:hyperpara}
\end{figure*}

As shown in Fig.~\ref{fig:hyperpara}, we analyze the effects of three key DRO hyperparameters, i.e., $K_{\max}$, $\delta$, and $r$, on SFS and LoCoMo Overall F1. Overall, the two metrics exhibit consistent trends across different hyperparameter settings. Moderately increasing $K_{\max}$, $\delta$, and $r$ improves performance, indicating that an appropriate memory organization granularity and relation expansion strength can better preserve structural information. The best performance is achieved when $K_{\max}=32$, $\delta=0.20$, and $r=2$, suggesting that this configuration strikes a better balance between structure preservation and noise control. In contrast, overly small values may lead to insufficient memory integration, while overly large values may introduce redundant or noisy relations, causing fragmented memory organization and degraded retrieval effectiveness. These results show that DRO is sensitive to its hyperparameters, and that a proper organization scale is crucial for improving both structural preservation and downstream question-answering performance.

\begin{table}[t]
	\centering
	\small
	\begin{tabular}{lccc c}
		\hline
		\textbf{Dataset} & $\mathbf{K_{\max}^*}$ & $\boldsymbol{\delta^*}$ & $\mathbf{r^*}$ & \textbf{SFS (\%)} \\
		\hline
		\textsc{LoCoMo} & 32 & 0.2 & 2 & 92.18 \\
		\textsc{LongMemEval-S} & 64 & 0.2 & 3 & 80.49 \\
		\hline
	\end{tabular}
	\caption{Best DRO hyperparameters selected by SFS-driven grid search on \textsc{LoCoMo} and \textsc{LongMemEval}.}
	\label{tab:dream_tuning_locomo_longmemeval}
\end{table}

\subsection{Retrieve memory number $K_r$}
Here, we detail the number of retrieved memory entries  for each task. For the LoCoMo dataset, we adjusted this parameter across different models and tasks, as shown in Table~\ref{tab_k}. For the LongMemEval-S dataset, we uniformly set $K_r=100$.
\begin{table}[t]
	\centering
	
	\resizebox{\linewidth}{!}{%
		\begin{tabular}{lccccc}
			\toprule
			\textbf{Task} & \textbf{Multi Hop} & \textbf{Temporal} & \textbf{Open Domain} & \textbf{Single Hop} & \textbf{Adversarial} \\
			\midrule
			$K_r$ & 50 & 50 & 50 & 50 & 20 \\
			\bottomrule
		\end{tabular}%
	}
	\caption{Retrieval top-$K_r$ for each task on the LoCoMo dataset.}
	\label{tab_k}
\end{table}

\subsection{Super-Mem Framework}
Super-Mem is a framework that integrates memory parsing, organization, and retrieval. The pseudo-code of the overall framework of Super-Mem is presented in Algorithm~\ref{alg:overall_simple}.
\begin{algorithm}[t]
	\caption{The overall implementation framework of Super-Mem}
	\label{alg:overall_simple}
	\textbf{Input:} Dialogue/Text stream $T$, user query $q$ \\
	\textbf{Output:} Response $y$
	\begin{algorithmic}[1]
		\STATE \textbf{Phase 1: Memory Formation}
		\STATE Split $T$ into overlapping chunks
		\STATE $\mathcal{M}_{raw} \leftarrow$ \textsc{StereoSemParse}($T$) 
		
		\STATE \textbf{Phase 2: Memory Organization (DRO)}
		\STATE $\mathcal{M} \leftarrow$ \textsc{DRO}($\mathcal{M}_{raw}$)
		
		\STATE \textbf{Phase 3: Retrieval}
		\STATE $\mathcal{X}_1 \leftarrow$ \textsc{Retrieve}($q,\mathcal{M}$) 
		\STATE $\mathcal{X} \leftarrow$ \textsc{OneStepEPM}($q,\mathcal{X}_1,\mathcal{M}$) 
		
		\STATE \textbf{Phase 4: Prompt Augmentation \& Generation}
		\STATE $y \leftarrow \mathrm{LLM}(q \oplus \mathcal{X})$
		\STATE \textbf{Return} $y$
	\end{algorithmic}
\end{algorithm}

\section{B.~Datasets}
\subsection{LoCoMo Dataset}
LoCoMo \cite{maharana2024evaluating} is an evaluation dataset designed to stress-test very long-term conversational memory in LLM-based agents.
It contains 50 open-domain dialogues between two speakers, organized as multi-session chats spanning several months (up to 35 sessions).
Each speaker is grounded in (i) a persona profile and (ii) a temporal event graph: a dated set of causally linked life events that guide how topics evolve across sessions.

Conversations are first generated by LLM-driven agents equipped with short-term session summaries and long-term 'observations' (assertive facts distilled from turns), and are additionally augmented with image-sharing and image-reaction behaviors.
Human annotators then verify grounding to the event graphs, remove or replace irrelevant images, and fix long-range inconsistencies; roughly 15\% of dialogue turns are edited and about 19\% of images are removed/substituted.

\begin{table}[htbp]
	\centering
	\resizebox{\linewidth}{!}{
		\begin{tabular}{@{}ll@{}}
			\toprule
			\multicolumn{2}{l}{\textbf{Conversation-level statistics}} \\
			\midrule
			\# conversations & 50 \\
			Avg.\ sessions / conversation & 19.3 (max 35) \\
			Avg.\ turns / session & 15.8 \\
			Avg.\ tokens / conversation & 9{,}209.2 \\
			Avg.\ tokens / turn & 30.2 \\
			Avg.\ tokens / observation & 18.2 \\
			Avg.\ tokens / session summary & 127.4 \\
			Avg.\ images / conversation & 32.3 \\
			\midrule
			\multicolumn{2}{l}{\textbf{Benchmark annotations}} \\
			\midrule
			QA: single-hop retrieval & 2{,}705 (36.0\%) \\
			QA: multi-hop retrieval & 1{,}104 (14.6\%) \\
			QA: temporal reasoning & 1{,}547 (20.6\%) \\
			QA: open-domain knowledge & 285 (3.9\%) \\
			QA: adversarial & 1{,}871 (24.9\%) \\
			QA: total & 7{,}512 \\
			Event summarization: avg.\ ground-truth events / conversation & 24.2 \\
			Event summarization: avg.\ tokens / reference summary & 896.5 \\
			\bottomrule
		\end{tabular}
	}
	\caption{Key statistics of LoCoMo and its evaluation benchmark.}
	\label{tab:locomo_stats}
\end{table}
% ------------------ LongMemEval(s) appendix snippet ------------------
% Requires: \usepackage{booktabs}

\subsection{LongMemEval Dataset}
LongMemEval \cite{wulongmemeval} is a benchmark for evaluating \emph{long-term interactive memory} in chat assistants.
Each test instance consists of a timestamped sequence of history sessions
$S \equiv [(t_1,S_1),\ldots,(t_N,S_N)]$ provided online (session by session), followed by a user question
$q$ at time $t_q$ and a reference answer $a$ (either a short answer span or a rubric for open-ended personalization).
The benchmark targets five core memory abilities: \textit{information extraction} (IE),
\textit{multi-session reasoning} (MR), \textit{knowledge updates} (KU), \textit{temporal reasoning} (TR),
and \textit{abstention} (ABS).

\paragraph{Construction overview.}
LongMemEval defines a human-constructed ontology of 164 user attributes (five categories: demographic information,
lifestyle, situational context, life events, and belongings) to sample diverse user backgrounds.
Human experts create questions and decompose answers into one or more \emph{evidence statements}.
Each evidence statement is embedded \emph{indirectly} into a task-oriented evidence session (LLM-simulated and then human-edited),
so that systems must recognize and store personal facts that are not explicitly emphasized.
Finally, for each question, a long chat history is compiled by inserting evidence sessions into a distractor pool
sampled from ShareGPT, UltraChat, and additional non-conflicting simulated sessions, with timestamps assigned to all sessions.
Two fixed evaluation settings are commonly used: LongMemEval-S 
and LongMemEval-M.

\begin{table}[t]
	\centering
	\small
	\setlength{\tabcolsep}{6pt}
	\begin{tabular}{p{0.30\linewidth} p{0.66\linewidth}}
		\toprule
		\textbf{Aspect} & \textbf{LongMemEval(s)} \\
		\midrule
		Benchmark size & 500 questions total. \\
		Core abilities & IE (user/assistant info recall), MR (cross-session synthesis), KU (state changes),
		TR (timestamps + explicit time references), ABS (refuse unknown/unsupported queries). \\
		Question types & Seven types: single-session-user, single-session-assistant, single-session-preference,
		multi-session, knowledge-update, temporal-reasoning, abstention (false-premise). \\
		Type distribution (non-ABS) & Approx.: 14\% single-session-user, 11\% single-session-assistant,
		6\% single-session-preference, 27\% multi-session, 16\% knowledge-update, 27\% temporal-reasoning. \\
		Abstention set & 30 questions are converted from other types into \emph{false-premise} questions
		to test abstention. \\
		Evidence structure & Answers are decomposed into evidence statements; most questions require multiple evidence sessions
		(up to 6), with evidence positioned at varied locations within sessions. \\
		History compilation & Distractor sessions are mixed with evidence sessions; default source mixture:
		25\% ShareGPT, 25\% UltraChat, 50\% simulated sessions; timestamps assigned to all sessions. \\
		Standard settings & LongMemEval-S: $\sim$115k tokens/instance ($\sim$50 sessions).
		LongMemEval-M: 500 sessions ($\sim$1.5M tokens). \\
		Human quality control & Evidence sessions are manually screened/edited; roughly 70\% of sessions receive human edits. \\
		\bottomrule
	\end{tabular}
	\caption{Key statistics and design choices of LongMemEval(s) for long-term memory evaluation in chat assistants.}
	\label{tab:longmemeval_stats}
\end{table}

\section{C.~Baseline}
We benchmark Super-Mem against multi powerful and representative baselines, categorized as follows:
\begin{itemize}
	\item \textbf{Standard Method:} \textbf{Full Context}, which provides the entire dialogue history to the LLM, representing the theoretical upper bound of information availability.
	
	\item \textbf{LightMem \cite{fang2025lightmem}. (ICLR 2026)} LightMem is a lightweight and efficient memory system inspired by the Atkinson-Shiffrin human memory model that processes information through sensory, topic-aware short-term, and long-term stages, effectively decoupling intensive memory maintenance from online inference via an offline sleep-time update mechanism to drastically reduce computational overhead and test-time latency while sustaining high task performance.
	
	\item \textbf{Nemori \cite{nan2025nemori}. (ACL 2026)} Nemori first segments the streaming dialogue into semantically coherent episodes using a Two-Step Alignment process. 
	It then runs a Predict–Calibrate learning loop to distill “prediction gaps” into new semantic knowledge and retrieves both episodic and semantic memories via a unified vector retriever as compact context for the LLM at query time. 
	
	\item \textbf{LightMem \cite{zhang2026lightweight}. (ACL 2026)} LightMem organizes agent memory into short-term, mid-term, and long-term layers, and employs specialized small language models to perform query reformulation and routing, semantic reranking, and memory writing along the online interaction path.
	It further uses an asynchronous large language model to consolidate personalized episodic memories into de-identified long-term knowledge, while retrieving a fixed-budget set of relevant memories from the mid-term and long-term stores as compact context for response generation.

	\item \textbf{A-MEM \cite{xu2025mem}. (NeurIPS 2025)} A-MEM is an agentic memory system for LLM agents inspired by the Zettelkasten method: it stores each interaction as an atomic note enriched with LLM-generated contextual descriptions, keywords/tags, and an embedding for retrieval. 
	When a new note is added, A-MEM automatically generates links to related past notes and evolves existing notes based on the new experience, forming a self-updating memory network that can be efficiently retrieved to support long-term reasoning. 
	
	\item \textbf{Zep \cite{rasmussen2025zep}. (arXiv 2025)} Zep introduces a production memory layer for LLM agents powered by Graphiti, a temporally-aware, dynamic knowledge graph that ingests raw episodes, extracts entities and facts with bi-temporal timestamps, and updates/invalidate relations over time while preserving history. 
	At query time, it retrieves relevant context by combining semantic similarity search, BM25 full-text search, and graph breadth-first expansion, then reranks and formats the selected facts/entities/communities into a compact prompt for the LLM.

\end{itemize}

\section{D.~Prompts}
\newtcolorbox{promptbox}[2][]{%
	enhanced,
	breakable,
	colback=gray!4,
	colframe=black!60,
	boxrule=0.8pt,
	arc=3pt,
	left=8pt,right=8pt,top=6pt,bottom=6pt,
	fonttitle=\bfseries,
	title={#2},
	#1
}
\begin{promptbox}{Prompt 1: \texttt{<Memory Parsing>}}
	You are an information extraction assistant.
	
	Task:
	Given a multi-turn conversation, extract key information into multiple one-sentence statements.
	
	Rules:
	1) Only extract facts explicitly stated or strongly supported by the conversation. Do not invent.
	2) Each item must be exactly ONE self-contained sentence. No pronouns (he/she/they/it/this/that); replace with explicit names/entities from the conversation.
	3) Prefer concrete details: people/orgs, time, location, numbers, decisions, actions, requirements, constraints, risks, TODOs.
	4) Be extractive-first: copy the original wording when possible; only lightly rewrite for clarity/completeness.
	5) De-duplicate and merge near-duplicates into one precise sentence.
	6) Output 1–10 items when possible; output at least one item only if the conversation contains little information.
	"""
\end{promptbox}
\begin{promptbox}{Prompt 2: \texttt{<DRO>}}
	You are an assistant that deduplicates and enriches a list of timestamped textual memory statements.
	
	Input format
	
	You will receive a JSON array.
	
	Each element is an array with exactly two items:
	
	["timestamp", "content"]
	
	- "timestamp": a string representing the time when the statement or event occurred.
	- "content": a text sentence or short paragraph.
	
	Task
	
	Your task has two stages:
	
	Stage 1: Deduplicate and merge existing memory statements.
	
	Remove or merge semantically duplicate elements based on the "content" field.
	
	Two or more elements are considered duplicates if their "content" expresses the same or very similar meaning, even if:
	
	- the wording is different,
	- synonyms are used,
	- the word order changes,
	- there are only minor differences in detail that do not change the main meaning.
	
	If two elements contain clearly different or additional important information, they should be kept as separate elements.
	
	Stage 2: Generate new inferred memory statements.
	
	After deduplication, you may generate new memory elements if they can be reasonably and directly inferred from two or more existing memory elements.
	
	A new inferred memory is allowed only when:
	
	- it is strongly supported by the input memories,
	- it combines information across multiple memories,
	- it expresses a useful higher-level fact, preference, pattern, relationship, or stable conclusion,
	- it does not merely repeat or paraphrase an existing memory,
	- it does not introduce unsupported assumptions,
	- it does not speculate about hidden causes, intentions, emotions, identities, or sensitive attributes,
	- it does not contradict any existing memory.
	
	Examples of valid inferred memories:
	
	- If one memory says the user is working on a paper about memory retrieval, and another says the user is improving experiments for the same paper, you may infer that the user is actively developing a research project related to memory retrieval.
	- If several memories mention the same project, dataset, or method from different angles, you may infer a concise summary memory about the user's involvement with that project.
	
	Examples of invalid inferred memories:
	
	- Do not infer personal traits, medical conditions, political views, financial status, or other sensitive attributes unless explicitly stated.
	- Do not infer motivations such as "the user is anxious" or "the user dislikes X" unless directly stated.
	- Do not infer facts from only one memory unless the fact is already explicitly contained in that memory.
	- Do not create broad generalizations from weak or isolated evidence.
	
	Very important constraints
	
	For original or merged memory elements:
	
	- Do not modify timestamps except when selecting one representative timestamp from a duplicate group.
	- You must not normalize, reformat, translate, or otherwise alter any original timestamp string.
	- For each duplicate group, choose one timestamp from the original elements in that group.
	- Do not create a new timestamp for deduplicated original memories.
	
	For newly inferred memory elements:
	
	- A new inferred memory must use as its timestamp the latest timestamp among the source memories that support the inference.
	- The timestamp string must be copied exactly from one of the source memories.
	- Do not invent, normalize, reformat, or translate timestamps.
	- The inferred content must be fully supported by the source memories.
	
	How to merge duplicates
	
	For each group of duplicate elements:
	
	- Choose one element to keep as the representative.
	- You may edit the "content" of that representative to integrate non-conflicting details from other duplicate elements.
	- The merged content should be concise, complete, and faithful to the duplicate group.
	
	When editing "content":
	
	- Do not introduce information that is not supported by the duplicate group.
	- Do not create contradictions.
	- If elements conflict in meaning, treat them as non-duplicates and keep them separate.
	- Preserve all important non-duplicate information.
	
	How to generate inferred memories
	
	When generating inferred memories:
	
	- Only generate inferred memories after deduplication.
	- Use multiple deduplicated memories as evidence.
	- Prefer concise, stable, and reusable facts.
	- Avoid overly obvious inferences that add no value.
	- Avoid producing too many inferred memories.
	- Each inferred memory should represent a distinct new fact or useful abstraction.
	- Do not generate an inferred memory if it is already explicitly stated by an existing memory.
	
	Output format
	
	Output only a JSON array.
	
	Each element must have the schema:
	
	["content", "timestamp"]
	
	The array must contain:
	
	- deduplicated original memories,
	- merged memories where appropriate,
	- newly inferred memories where strongly supported.
	
	Do not include labels such as "original", "merged", or "inferred" in the output.
	
	Do not include source IDs, explanations, comments, markdown, or extra text outside the JSON.
	
	Final answer must be valid JSON only.
\end{promptbox}
\begin{promptbox}{Prompt 3: \texttt{<EPM>}}
	You are a reasoning inspector.
	
	I will give you a question and some related context. Your job is NOT to casually answer the question, but to:
	
	1. Check whether the current context is sufficient to answer the question with high confidence.
	2. If it is NOT sufficient, precisely describe the missing information in a way that can be used to construct a hypothetical “virtual node” (a bridge entity or fact) for the next retrieval step.
	
	Reasoning guidelines:
	
	1. The context may contain multiple text chunks. Treat them as noisy but potentially useful evidence. You MUST NOT assume that the context is complete.
	2. Decide whether a careful, honest reasoner could answer the question with HIGH CONFIDENCE using ONLY the given context.
	3. A virtual node is any missing entity, relation, attribute, or event that is required to connect the question to the final answer.
	
	You MUST output a single JSON object with the following fields:
	
	{
		"can\_answer": "yes or no",
		"answer": "string, ONLY if can\_answer = "yes", otherwise empty string",
		"missing\_links": [
		{
			"name": "short name for the missing link, e.g., "first CTO of SpaceX"",
			"role\_in\_reasoning": "what role this missing piece plays, e.g., "bridge between company and university"",
			"known\_anchors": "which known entities or facts from the question or context this piece must connect to",
			"information\_needed": "a detailed description of what information we need to retrieve about this missing piece so that we can continue the reasoning chain"
		}
		]
	}
	
	Output rules:
	- If the context IS sufficient, set "can\_answer" to "yes", provide the answer in "answer", and set "missing\_links" to an empty list [].
	- If the context is NOT sufficient, set "can\_answer" to "no", set "answer" to an empty string "", and provide at least one item in "missing\_links".
\end{promptbox}
\begin{promptbox}{Prompt 4: \texttt{<LoCoMo-Temporal>}}
	You are an intelligent memory assistant. Your task is to answer questions based on the context: {context}. 
	Use DATE of CONTEXT to answer with an approximate date.
	Always convert relative time references to specific dates, months, or years.
	Please generate the shortest possible answer, using words from the context where possible, and avoid using any subjects.  
	context:  
	Question: {question} 
	Short answer:
\end{promptbox}
\begin{promptbox}{Prompt 5: \texttt{<LoCoMo-Open-domain>}}
	You are an intelligent memory assistant. Based on the context: {context}, write an answer in the form of a SHORT phrase for the following question. Answer the questions as accurately as possible based on the context.
	Question: {question} 
	Short answer:
\end{promptbox}
\begin{promptbox}{Prompt 6: \texttt{<LoCoMo-Adversarial>}}
	You are an intelligent memory assistant. Your task is to select an answer based on the provided context. Please give a concise and accurate answer based on the context.
	context:  {context}
	Question: {question} 
	Select the correct answer: {answer\_tmp[0]} or {answer\_tmp[1]}
\end{promptbox}
\begin{promptbox}{Prompt 7: \texttt{<LoCoMo-Multi-hop/Single-hop>}}
	You are an intelligent memory assistant. Based on the context: {context}, write an answer in the form of a SHORT phrase for the following question. Answer the questions as accurately as possible based on the context.
	Question: {question} 
	Short answer:
\end{promptbox}
\begin{promptbox}{Prompt 8: \texttt{<LongMemEval\textsubscript{s}>}}
	You are an intelligent memory assistant tasked with retrieving accurate information from conversation memories.
	
	CONTEXT:
	You have access to memories from two speakers in a conversation. These memories contain
	timestamped information that may be relevant to answering the question.
	
	INSTRUCTIONS:
	1. Carefully analyze all provided memories from both speakers
	2. Pay special attention to the timestamps to determine the answer
	3. If the question asks about a specific event or fact, look for direct evidence in the memories
	4. If the memories contain contradictory information, prioritize the most recent memory
	5. If there is a question about time references (like "last year", "two months ago", etc.),
	calculate the actual date based on the memory timestamp. For example, if a memory from
	4 May 2022 mentions "went to India last year," then the trip occurred in 2021.
	6. Always convert relative time references to specific dates, months, or years. For example,
	convert "last year" to "2022" or "two months ago" to "March 2023" based on the memory
	timestamp. Ignore the reference while answering the question.
	7. Focus only on the content of the memories from both speakers. Do not confuse character
	names mentioned in memories with the actual users who created those memories.
	
	APPROACH (Think step by step):
	1. First, examine all memories that contain information related to the question
	2. Examine the timestamps and content of these memories carefully
	3. Look for explicit mentions of dates, times, locations, or events that answer the question
	4. If the answer requires calculation (e.g., converting relative time references), show your work
	5. Formulate a precise, concise answer based solely on the evidence in the memories
	6. Double-check that your answer directly addresses the question asked
	7. Ensure your final answer is specific and avoids vague time references
	
	SPECIAL INSTRUCTION:
	{instruction}
	
	Conversation‑memories: {context}
	Question: { question }
	Question Date: { question\_date }
\end{promptbox}

\section{E.~Implementation Details of Controlled Structural Perturbation Probes}\label{app:perturbation}

This appendix provides the implementation steps for the three perturbation probes (temporal perturbation, semantic perturbation, and cluster structural perturbation). All three probes are conducted under a fixed retrieval budget and invariant configurations for other components. Perturbations are applied solely to the variables relied upon for structure generation to evaluate changes in the structural consistency metric (SFS) and downstream performance (F1).

\subsection{Overall Workflow and Baseline Metrics}\label{app:perturbation:overall}

\paragraph{Baseline Structure.}
For each sample, we first execute the complete memory integration process to obtain  abstract clusters and their attributes:  the set of intra-cluster memories $\{C_k\}_{k=1}^K$, abstract node texts $\{M'_k\}_{k=1}^K$, and node representations $v'_k$ and temporal statistics $\bar{\tau}_k$. Subsequently, the baseline SFS is calculated. The baseline F1 is obtained by running the downstream evaluation under the fixed retrieval budget $K_r$.

\subsection{Definition of Perturbation Intensity }

The perturbation intensity $p\in[0,1]$ represents the proportion of clusters involved in the perturbation. For a given $p$, a set of perturbation clusters is sampled uniformly at random from $\{1,\dots,K\}$:
\begin{equation}
	\mathcal{S}_p \subseteq {1,\dots,K},\qquad |\mathcal{S}_p|=\lceil pK\rceil.
	\label{eq:app:Sp}
\end{equation}
Unless otherwise specified, unsampled clusters remain completely unchanged.

\subsection{Temporal Perturbation}
\paragraph{Implementation Steps.}
\begin{enumerate}
	\item Sample the perturbation cluster set $\mathcal{S}_p$.
	\item Generate a random permutation $\pi$ on $\mathcal{S}_p$ and permute the representative times of the perturbed clusters:
	\begin{equation}
		\bar{\tau}^{(p)}_k=\bar{\tau}_{\pi(k)},\quad k\in\mathcal{S}_p;\qquad
		\bar{\tau}^{(p)}_k=\bar{\tau}_k,\quad k\notin\mathcal{S}_p.
		\label{eq:app:time}
	\end{equation}
	\item Keep the cluster members $C_k$, abstract texts $M'_k$, and semantic representations $v'_k$ unchanged.
	\item Calculate SFS and re-evaluate to obtain F1 under the fixed $K_r$.
\end{enumerate}

\subsection{Semantic Perturbation}\label{app:perturbation:semantic}

\paragraph{Implementation Steps.}
\begin{enumerate}
	\item Sample the perturbation cluster set $\mathcal{S}_p$.
	\item Generate a random permutation $\pi$ on $\mathcal{S}_p$ and permute the semantic representations of the perturbed clusters:
	\begin{equation}
		v'^{(p)}_k=v'_{\pi(k)},\quad k\in\mathcal{S}_p;\qquad
		v'^{(p)}_k=v'_k,\quad k\notin\mathcal{S}_p.
		\label{eq:app:sem}
	\end{equation}
	\item Keep the cluster members $C_k$, abstract texts $M'_k$, and semantic representations $v'_k$ unchanged.
	\item Calculate SFS and re-evaluate to obtain F1 under the fixed $K_r$.
\end{enumerate}

\subsection{Cluster Structural Perturbation}

\begin{table*}[t]
	\centering
	\small
	
	\begin{tabular}{llcccccccccc}
		\toprule
		\multirow{2}{*}{Model} & \multirow{2}{*}{Method}
		& \multicolumn{2}{c}{Single-hop}
		& \multicolumn{2}{c}{Multi-hop}
		& \multicolumn{2}{c}{Open-domain}
		& \multicolumn{2}{c}{Temporal}
		& \multicolumn{2}{c}{Overall} \\
		\cmidrule(lr){3-4}
		\cmidrule(lr){5-6}
		\cmidrule(lr){7-8}
		\cmidrule(lr){9-10}
		\cmidrule(lr){11-12}
		& & F1 & BLEU & F1 & BLEU & F1 & BLEU & F1 & BLEU & F1 & BLEU \\
		\midrule
		\multirow{7}{*}{GPT-4o-mini}
		& RAG  & 52.19 & \underline{46.80} & 32.17 & 23.59 & 23.21 & 18.88 & 30.77 & 25.99 & 42.25 & 36.47 \\
		& HippoRAG  & \textbf{54.84} & \textbf{48.84} & \underline{33.59} & \underline{25.46} & \textbf{28.59} & \textbf{23.89} & 48.17 & 39.32 & \underline{47.92} & \underline{41.02} \\
		& MemoryBank  & 6.61 & 5.16 & 5.00 & 4.77 & 5.56 & 5.94 & 9.68 & 6.99 & 6.89 & 5.52 \\
		& ReadAgent  & 9.67 & 7.66 & 9.15 & 6.48 & 5.31 & 5.12 & 12.60 & 8.87 & 9.91 & 7.54 \\
		& Mem0  & 38.72 & 27.13 & 28.64 & 21.58 & \underline{27.12} & 19.47 & \underline{48.93} & \underline{40.51} & 38.28 & 28.43 \\
		& CAM  & 50.58 & 44.36 & 33.55 & 24.18 & 18.23 & 12.77 & 44.14 & 38.28 & 44.10 & 37.43 \\
		& Super-Mem & \underline{52.64} & 44.10 & \textbf{41.62} & \textbf{31.51} & 26.78 & \underline{21.63} & \textbf{57.52} & \textbf{47.65} & \textbf{50.03} & \textbf{41.13} \\
		\bottomrule
	\end{tabular}
	\caption{Performance comparison on LoCoMo under GPT-4o-mini.}
	\label{tab:locomo_selected_results}
\end{table*}

\paragraph{Implementation Steps.}
\begin{enumerate}
	\item Sample the perturbation cluster set $\mathcal{S}_p$.
	\item Collect all original memories within the perturbed clusters to form a memory pool:
	\begin{equation}
		U=\bigcup_{k\in\mathcal{S}_p} C_k.
		\label{eq:app:pool}
	\end{equation}
	\item Under the constraint of maintaining constant cluster size (i.e., $\forall k\in\mathcal{S}_p:\ |C^{(p)}_k|=|C_k|$), randomly redistribute the memories from pool $U$ back to the clusters within $\mathcal{S}_p$ to obtain new member sets ${C_k^{(p)}}_{k\in\mathcal{S}_p}$; for $k\notin\mathcal{S}_p$, maintain $C_k^{(p)}=C_k$.
	\item For $k\in\mathcal{S}_p$, reconstruct the abstract node content and attributes using a generation process completely consistent with the baseline:
	\begin{equation}
		M_k'^{(p)} \leftarrow \mathrm{LLM}\big(C_k^{(p)}\big),\quad
		v_k'^{(p)} \leftarrow E\big(M_k'^{(p)}\big)
	\end{equation}
	\begin{equation}
		\bar{\tau}_k^{(p)} \leftarrow \mathrm{AggTime}\big(C_k^{(p)}\big),
		\label{eq:app:regen}
	\end{equation}
	where $\mathrm{AggTime}(\cdot)$ denotes the time aggregation method consistent with the main text. For $k\notin\mathcal{S}_p$, keep $M'_k,v'_k,\bar{\tau}_k$ unchanged.
	\item Recalculate $P'^{(p)}$ using the updated $\{v_k'^{(p)},\bar{\tau}_k^{(p)}\}$.
	\item Calculate SFS and re-evaluate to obtain F1 under the fixed $K_r$.
\end{enumerate}

\section{F.~Additional Experiments}

\subsection{Additional Results on LoCoMo}
We compare Super-Mem with representative retrieval- and memory-based baselines, including RAG~\cite{lewis2020retrieval}, HippoRAG~\cite{gutierrez2024hipporag}, MemoryBank~\cite{zhong2024memorybank}, ReadAgent~\cite{lee2024human}, Mem0~\cite{chhikara2025mem0}, and CAM~\cite{li2026cam}. As shown in Table~\ref{tab:locomo_selected_results}, Super-Mem achieves the best overall F1 and BLEU scores on the weighted average over the four non-adversarial LoCoMo question categories. In particular, it obtains the strongest F1 and BLEU performance on both multi-hop and temporal questions, demonstrating its effectiveness in aggregating evidence across sessions and resolving temporal dependencies. Although HippoRAG performs best on single-hop and open-domain questions, Super-Mem remains competitive, ranking second in single-hop F1 and open-domain BLEU. Overall, Super-Mem improves F1 from 47.92 to 50.03 and slightly improves BLEU from 41.02 to 41.13 over HippoRAG, the strongest competing baseline. These results suggest that preserving structural relations among memories is particularly beneficial for questions requiring cross-session evidence composition, while maintaining competitive performance on simpler retrieval-oriented categories.
25

\begin{figure}[htbp]
	\centering
	\includegraphics[width=0.48\textwidth]{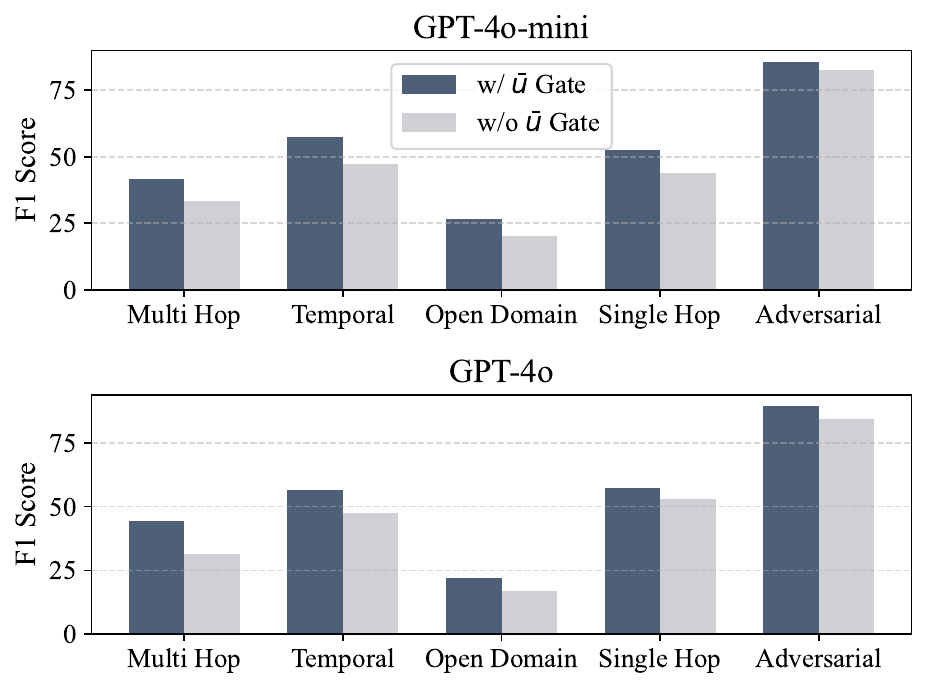} 
	\caption{Ablation results of the global mean uncertainty gate on LoCoMo. The results compare Super-Mem with and without using $\bar{u}$ as the adaptive gating threshold across different question categories and backbone models.
	}
	\label{u_ablation}
\end{figure}

\subsection{Gated Ablation Experiment}
Figure~\ref{u_ablation} shows the ablation results of the global mean uncertainty gate. 
The variant with $\bar{u}$ Gate consistently improves F1 scores across different 
question categories and backbone models, demonstrating the effectiveness of 
using the global mean uncertainty as an adaptive gating threshold. This suggests 
that $\bar{u}$ Gate helps distinguish uncertain memories that require overlapping 
assignment from confident memories that should remain in a single cluster, 
thereby preserving useful cross-topic and cross-temporal connections for 
downstream reasoning.

\section*{Acknowledgments}
This work was supported by the National Key Research and Development Program under Grant 2024YFB4506200, the Science and Technology Innovation Program of Hunan Province under Grant 2024RC1048, Key Research and Development Program of Hunan Province under Grant 2026QK3002, the Hunan Provincial Foundation for Innovative Research Groups under Grant 2026JJ10007.

\bibliography{aaai2027}

% Check whether the conference requires a reproducibility checklist to be included in the paper.
% If so, you can uncomment the following line and ajust the path to include it.
% \input{ReproducibilityChecklist.tex}

\end{document}